\documentclass[final,5p,times,twocolumn,authoryear]{elsarticle}

\biboptions{authoryear,round}
\journal{Expert Systems with Applications}
\usepackage[T1]{fontenc}
\usepackage[utf8]{inputenc}
\usepackage{amsmath,amssymb,bm,mathtools}
\usepackage{graphicx}
\usepackage{booktabs,multirow,makecell,tabularx,array}
\usepackage{threeparttable}
\usepackage{algorithm}
\usepackage{algpseudocode}
\usepackage{enumitem}
\usepackage{float}
\usepackage{xcolor}
\usepackage{url}
\usepackage{hyperref}
\usepackage{microtype}
\usepackage{caption}
\usepackage{placeins}
\usepackage{etoolbox}
\DeclareCaptionFont{singlespacing}{\linespread{1}\selectfont}
\AtBeginEnvironment{figure}{\linespread{1}\selectfont}
\AtBeginEnvironment{figure*}{\linespread{1}\selectfont}
\AtBeginEnvironment{table}{\linespread{1}\selectfont}
\AtBeginEnvironment{table*}{\linespread{1}\selectfont}
\AtBeginEnvironment{algorithm}{\linespread{1}\selectfont}
\AtBeginEnvironment{algorithm*}{\linespread{1}\selectfont}

\graphicspath{{./}}
\hypersetup{
  pdfauthor={},
  colorlinks=true,
  linkcolor=blue,
  citecolor=blue,
  urlcolor=blue
}
\renewcommand{\arraystretch}{1.12}

\makeatletter
\let\ps@pprintTitle\ps@plain
\makeatother

\begin{document}

\begin{frontmatter}

\title{MMedVLM-GR: A Task-Aware Group-Relative Optimization Framework for Medical Visual Question Answering and Radiology Report Generation}


\author[haims,henu]{Haichao Du\corref{cor1}}
\ead{duhaichao20@mails.ucas.ac.cn}

\author[zzu]{Jie Zhao\corref{cor1}}
\ead{zhaojie@zzu.edu.cn}

\author[zzu]{FangFang Cui}
\ead{ifcccuiff@zzu.edu.cn}

\author[henu]{Yaliang Zhao}
\ead{ylzhao@henu.edu.cn}

\author[aynu]{An Guo}
\ead{guoan@aynu.edu.cn}

\author[zzu]{Jia Li}
\ead{lijia1226@zzu.edu.cn}


\affiliation[haims]{
    organization={Henan Academy of Innovations in Medical Science},
    city={Zhengzhou},
    postcode={450000},
    state={Henan},
    country={China}
}

\affiliation[zzu]{
    organization={The National Engineering Laboratory for
    Internet Medical Systems and Applications,
    The First Affiliated Hospital of Zhengzhou University},
    city={Zhengzhou},
    postcode={450052},
    country={China}
}

\affiliation[aynu]{
    organization={School of Computer \& Information Engineering,
    Anyang Normal University},
    city={Anyang},
    postcode={455000},
    state={Henan},
    country={China}
}

\affiliation[henu]{
    organization={Henan University},
    addressline={85 Minglun Street},
    city={Kaifeng},
    state={Henan},
    postcode={475001},
    country={China}
}


\cortext[cor1]{
    Corresponding authors: Haichao Du and Jie Zhao.
    Editorial correspondence: Haichao Du,
    Henan University, 85 Minglun Street,
    Kaifeng, Henan 475001, China.
    Email: \texttt{duhaichao20@mails.ucas.ac.cn}.
}


\nonumnote{
    ORCID (Haichao Du): 0009-0007-3203-8352.
}

\begin{abstract}
Ranking responses to a single medical image does not directly teach a model how the likelihood of a finding should change across examinations.
We propose MMedVLM-GR, which uses group relative policy optimization to train separate models for medical visual question answering and radiology report generation.
For question answering, we reward normalized matches for closed answers and use token F1 to give partial credit for open answers.
For report generation, a frozen GREEN evaluator scores candidate reports, and a pairing loss compares the likelihood of the same statement across two examinations whose reference reports explicitly disagree about the finding.
Open answer recall and closed answer match reach 62.93\% and 79.57\% on SLAKE and 39.46\% and 75.12\% on VQA-RAD, respectively.
On 590 single-view IU-Xray examinations, the model achieves 25.35 BLEU, 34.55 ROUGE-L, and 37.37 METEOR, gains of 4.23, 0.51, and 5.61 points over training without pairing in a single run.
After supervised adaptation to CheXpert Plus, the report model scores 14.57, 19.93, and 15.46 on the same metrics across 483 examinations.
\end{abstract}


\end{frontmatter}

\section{Introduction}

A radiology report can describe a normal heart in one sentence and an enlarged cardiac silhouette in the next. A short answer can name the correct abnormality yet place it on the wrong side. Both errors matter for medical visual question answering (Med-VQA) and radiology report generation (RRG), but the two tasks place different demands on a model. A question specifies which aspect of an image to examine. A report requires the model to select several findings, describe their location and severity, and keep those statements consistent throughout the text.

Supervised fine-tuning (SFT) adapts a model to medical images by maximizing the likelihood of reference answers or reports~\citep{llava_med2023}. This objective rewards reproduction of the reference sequence but gives no direct feedback on alternative responses sampled from the model. A common report template, for example, can match much of the reference while omitting a focal abnormality. Expert review of detailed reasoning traces can provide additional supervision, but collecting such annotations at scale is costly. Direct preference optimization (DPO) instead compares preferred and dispreferred responses to the same input~\citep{dpo2023}. MMedPO also compares responses under original and perturbed visual inputs by adding noise to lesion regions. It weights the resulting preferences by clinical relevance~\citep{mmedpo2025}. A preference over entire reports, however, can reflect differences in wording or length as well as differences in the findings they describe. Offline pairs may also miss errors that emerge as the policy changes. In our local evaluation, a single report accounted for 542 of 590 outputs from one MMedPO checkpoint on IU-Xray. This observation is specific to that checkpoint and decoding protocol.

Group relative policy optimization (GRPO) samples several responses to each input and updates the policy according to their relative rewards~\citep{deepseekmath2024}. This allows the scoring rule to reflect the task. Exact agreement can be informative for a closed question, partial overlap can distinguish incomplete open answers, and a report may contain both correct and erroneous findings. Yet all candidates within a group describe the same image. A high score for a report that mentions cardiomegaly tells us little about whether the model would assign a lower likelihood to that statement for an examination whose reference explicitly describes a normal heart. More generally, studies of visual reasoning show that correct answers can mask changes in the evidence supporting a prediction~\citep{shi2026stability} and that apparent spatial reasoning can persist after the image is removed~\citep{liao2026decodable}.

We propose MMedVLM-GR to compare candidate responses within an examination and, for report generation, the same statement across examinations. We train separate models for Med-VQA and RRG using the same GRPO procedure. The VQA model scores closed answers by normalized matching and open answers by token F1. A frozen GREEN evaluator~\citep{green2024} scores candidate reports against the reference by counting matched findings and clinically significant errors. To supervise individual findings without region annotations, we pair two distinct examinations whose reports explicitly disagree about a finding. For a fixed statement $f$, an auxiliary loss encourages a higher mean log likelihood under the supporting image $I^+$ than under the conflicting image $I^-$. This comparison keeps the wording fixed and provides a training signal separate from the rewards used to rank sampled reports.

Our contributions are threefold.
\begin{enumerate}[leftmargin=2em]
  \item We adapt group relative policy optimization to short medical answers and complete radiology reports. Separate reward functions account for answer type and finding errors while allowing each model to retain its own backbone and trainable parameters.
  \item We introduce a fact pairing loss that compares a fixed statement across images using supervision from existing reports. Requiring explicit evidence for both states excludes uncertain and unmentioned findings from negative examples.
  \item We evaluate Med-VQA on SLAKE and VQA-RAD. In a controlled VQA-RAD comparison, GRPO improves open answer recall over SFT with little change in closed answer match. On IU-Xray, pairing improves all three text scores in a single run but increases truncation. We also evaluate supervised adaptation to CheXpert Plus.
\end{enumerate}

\section{Related Work}

\subsection{Medical Visual Question Answering and Radiology Report Generation}

Medical visual question answering (Med-VQA) asks a model to identify the evidence needed to answer a specific question. VQA-RAD pairs radiological images with questions written by clinicians~\citep{vqarad2018}, while SLAKE includes semantic annotations and questions that require medical knowledge~\citep{slake2021}. PubMedCLIP adapts visual and textual representations using biomedical image and text pairs~\citep{pubmedclip2023}. LLaVA-Med uses a curriculum of biomedical instructions~\citep{llava_med2023}, and Med-Flamingo learns from interleaved images and text to answer questions given a few examples~\citep{med_flamingo2023}. Radiology report generation (RRG) requires the model to decide which findings to describe and how to relate them across sentences. The Memory-driven Transformer tracks previously generated content in a relational memory~\citep{memory_transformer2020}. General vision and language models such as Qwen2-VL~\citep{qwen2vl2024} also provide a basis for generating reports from images and instructions. However, training on reference sequences alone gives no explicit ranking of alternative answers or reports that the model generates for the same input.

\subsection{Visual Grounding and Preference Optimization}

One approach to visual grounding aligns image features with the relevant parts of a description. HiMo-CLIP aligns images with both complete descriptions and their semantic components~\citep{wu2026himo}. SAVERA combines original and adapted visual features to retain image information during captioning and question answering~\citep{shen2026savera}. In medical VQA, A$^3$Tune uses SAM and BioMedCLIP to identify regions relevant to the question and adjusts selected attention heads. Its A$^3$MoE module selects parameters according to the image and question~\citep{a3tune2025}. A second approach uses preferences over generated responses. Direct preference optimization (DPO) increases the relative likelihood of a preferred response without training a separate reward model~\citep{dpo2023}. MMedPO constructs dispreferred responses by introducing factual errors or perturbing lesion regions and weights the resulting pairs by clinical relevance~\citep{mmedpo2025}. DEPO perturbs multimodal evidence and resamples dispreferred responses~\citep{depo2026}, while Anyprefer combines a target model, a judge, and external tools to construct preferences~\citep{anyprefer2025}. However, a preference between two complete responses leaves open how the likelihood of a particular statement should change when the image changes.

\subsection{Reinforcement Learning for Medical Vision-Language Models}

Sequence rewards allow a model to learn from the quality of its own generations. Self-Critical Sequence Training uses the reward of a caption produced by the model's inference procedure as a baseline~\citep{scst2017}. Group relative policy optimization (GRPO) instead estimates an advantage for each candidate from the distribution of rewards for the same input~\citep{deepseekmath2024}. In general visual reasoning, Active Zero uses GRPO to train a solver with accuracy rewards derived from consensus answers~\citep{he2026activezero}. In medical reasoning, MedVLM-R1 rewards answer accuracy and format~\citep{medvlm_r1_2025}, and MedGround-R1 combines spatial and semantic rewards with intermediate bounding boxes~\citep{medgroundr1_2025}. Med-VRAgent uses trajectories from Monte Carlo tree search to train a visual reasoning agent with proximal policy optimization~\citep{medvragent2025}. For report generation, EditGRPO incorporates sentence corrections into online sampling and scores the resulting reports with clinical rewards~\citep{editgrpo2025}. However, when all candidates in a group share one image, their rewards cannot directly compare the same finding across examinations with conflicting evidence.

\section{Method}

\subsection{Overall Framework}

\begin{figure*}[!t]
  \centering
  \includegraphics[width=\linewidth]{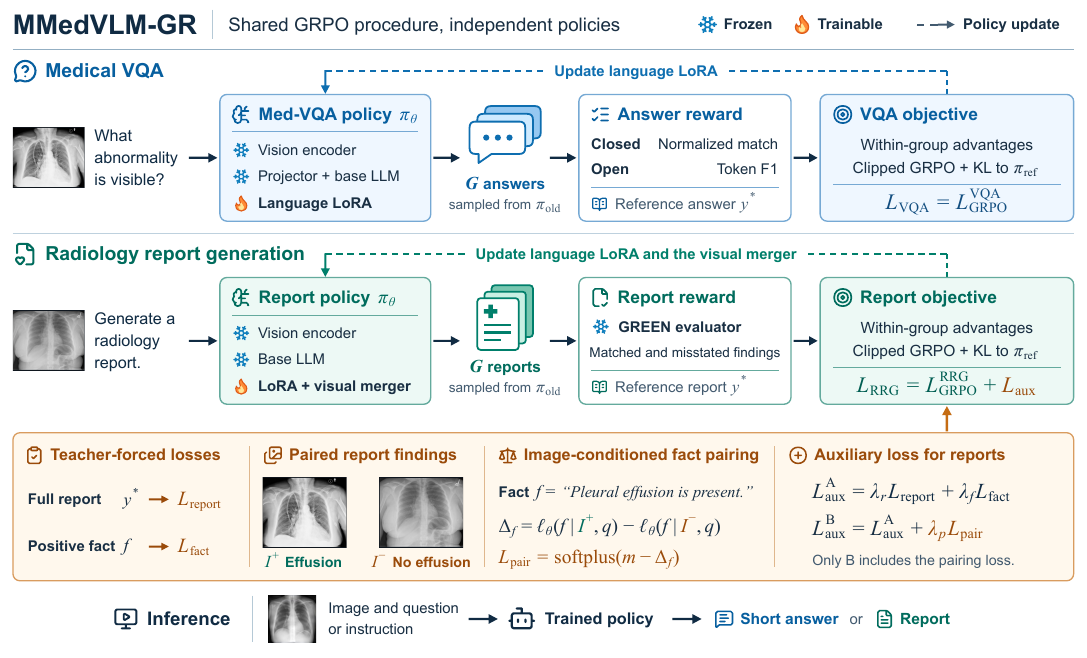}
  \caption{Training and inference in MMedVLM-GR. The VQA model scores answers by normalized matching or token F1 . The report model uses GREEN to score sampled reports . Both use clipped policy updates with a frozen reference policy. For report generation, configurations A and B also learn from complete reports and positive findings. Only B adds the comparison of a fixed statement across images . This term contributes to the loss separately from the rewards used to rank candidates. Of 128 attempts per configuration, A completes 126 updates and B completes 125 because some GREEN outputs cannot be parsed reliably. Inference requires neither reference text nor an evaluator.}
  \label{fig:framework}
\end{figure*}

Given a medical image $I$ and a question or instruction $q$, MMedVLM-GR generates either a short answer or a radiology report (Fig.~\ref{fig:framework}). The two models have separate backbones and trainable parameters. Each samples $G$ responses to the same input, scores them against a reference, and uses the relative rewards to update its policy. For medical visual question answering (Med-VQA), the score depends on the answer type. For radiology report generation (RRG), the score depends on which findings the candidate report matches or misstates.

Report training also compares a fixed statement across examinations. We select pairs of images whose reference reports explicitly disagree about a finding and encourage the model to assign higher likelihood to the statement for the supporting examination. This comparison provides an auxiliary loss alongside supervision from complete reports and individual positive findings. At inference, each model needs only the image and the question or instruction.

\subsection{Task Formulation and Model Adaptation}

For task $\tau\in\{\mathrm{VQA},\mathrm{RRG}\}$, each training example $(I,q,y^*)$ contains one or more medical images $I$, a question or report instruction $q$, and a reference answer or report $y^*$. The policy generates the sequence $y$ autoregressively according to
\begin{equation}
\pi_\theta(y\mid I,q)
=
\prod_{t=1}^{|y|}
\pi_\theta(y_t\mid I,q,y_{<t}).
\label{eq:autoregressive}
\end{equation}

For VQA, we train low-rank adaptation (LoRA) modules~\citep{lora2021} in the language component of LLaVA-Med v1.5. We freeze the vision encoder, multimodal projector, and base language model. For RRG, we train the language LoRA modules and visual merger of a Qwen2-VL checkpoint and freeze all remaining weights. During both training and evaluation, the frozen visual backbone uses FP32 and the math implementation of scaled dot product attention (SDPA), while the language component uses BF16.

We distinguish three policies by their roles in training. The initial policy $\pi_0$ supplies the starting weights. The rollout policy $\pi_{\mathrm{old}}$ samples responses and supplies the denominator of the importance ratio. The frozen reference policy $\pi_{\mathrm{ref}}$ anchors the Kullback--Leibler (KL) penalty. For VQA experiments initialized from the base model, that model also serves as $\pi_{\mathrm{ref}}$. Both report configurations, A and B, use the same SFT checkpoint (\texttt{unique768}) for initialization and as the frozen reference. The reference text $y^*$ supplies supervision for scoring and teacher forcing. The policy never receives the evaluator's output as input.

\subsection{Task-Specific Reward Design}

For each input $x=(I,q)$, the rollout policy $\pi_{\mathrm{old}}$ samples $G$ candidates $\{y_i\}$. We score each candidate $y$ against the reference $y^*$. For VQA, the reward is
\begin{equation}
r_{\mathrm{VQA}} =
\begin{cases}
\mathbb{1}[c(y)=c(y^*)], & \text{closed-ended},\\
F_1(y,y^*), & \text{open-ended}.
\end{cases}
\label{eq:vqa-reward}
\end{equation}

For closed answers, $c$ denotes answer normalization. The parser rejects conflicting yes/no polarities and otherwise requires an exact match after normalization. For open answers, we compute F1 over the normalized token multisets,
\begin{equation}
F_1(y,y^*)=\frac{2PR}{P+R},
\end{equation}
where $P$ and $R$ denote token precision and recall. Overlap counts retain token multiplicity under fixed normalization and tokenization rules. We assign zero reward when $P+R=0$. The evaluation protocol uses a more permissive matching rule for comparability with prior work. We examine exact matching and a penalty for negation errors separately in the ablations.

For RRG, the frozen GREEN evaluator compares each candidate report with its reference~\citep{green2024}. For a valid evaluation, we compute the reward as
\begin{equation}
r_{\mathrm{RRG}}=\frac{M}{M+E},
\label{eq:rrg-reward}
\end{equation}
where $M$ counts matched findings and $E$ counts clinically significant errors. We parse both counts from GREEN's output without independent radiologist annotation. Unsupported report formats, ambiguous counts, and parsing failures yield invalid feedback. Section~\ref{sec:training} describes how we handle the affected groups.

\subsection{Group-Relative Policy Optimization}

For the $G$ responses to a given input, let $\bar r$ and $s_r$ denote the mean and population standard deviation of the rewards. The relative advantage of response $i$ is
\begin{equation}
\hat A_i=\frac{r_i-\bar r}{s_r+\epsilon}.
\label{eq:advantage}
\end{equation}

If reward dispersion falls below the implementation threshold, we set all advantages in the group to zero to avoid amplifying numerical noise. For token $t$ of candidate $i$, the importance ratio between the current policy and the rollout policy is
\begin{equation}
\rho_{i,t}
=
\frac{\pi_\theta(y_{i,t}\mid I,q,y_{i,<t})}
{\pi_{\mathrm{old}}(y_{i,t}\mid I,q,y_{i,<t})}.
\label{eq:importance-ratio}
\end{equation}

To limit the incentive for large policy changes, we use the clipped surrogate
\begin{equation}
\begin{aligned}
s_{i,t}=\min\bigl\{&\rho_{i,t}\hat A_i,\\
&\operatorname{clip}(\rho_{i,t},1-\eta,1+\eta)\hat A_i\bigr\}.
\end{aligned}
\label{eq:clipped-surrogate}
\end{equation}

We average over the valid generated tokens of each response and then over the $G$ responses. Including the reference policy penalty gives
\begin{equation}
\mathcal{L}_{\mathrm{GRPO}}
=
-\frac{1}{G}\sum_{i=1}^{G}\frac{1}{T_i}
\sum_{t=1}^{T_i}
\left(s_{i,t}-\beta k_{i,t}\right).
\label{eq:grpo-loss}
\end{equation}
Here, $T_i$ counts the valid generated tokens in response $i$, $\eta$ controls clipping, $\beta$ weights the KL penalty, and $\epsilon$ stabilizes the normalization in Eq.~\eqref{eq:advantage}. For each sampled token, we compute
\begin{equation}
\begin{aligned}
k_{i,t}&=\exp(d_{i,t})-d_{i,t}-1,\\
d_{i,t}&=\log\pi_{\mathrm{ref}}-\log\pi_\theta,
\end{aligned}
\end{equation}
where both policies score the same token given the same prefix and input. The loss excludes prompt tokens. For report generation, we disable dropout before updating the parameters and check that replay reproduces the rollout log probabilities. When all advantages are zero, the KL penalty and the auxiliary report losses can still contribute gradients.

\subsection{Image-Conditioned Fact Pairing}

The GREEN reward compares several reports for one image. To compare one statement across images, we extract explicit assertions and denials of selected findings from the training reports. We discard uncertain statements, comparisons with prior examinations, and sentences with ambiguous negation. For a statement $f$, we form a triplet $(I^+,I^-,f)$ only if the report for $I^+$ explicitly supports $f$ and the report for $I^-$ explicitly contradicts it. A report that omits the finding cannot supply a negative example. The resulting labels provide weak supervision from text. Radiologists did not independently verify these pairs against the images.

We score $f$ by averaging the log probabilities of its tokens under teacher forcing,
\begin{equation}
\ell_\theta(f\mid I,q)
=
|f|^{-1}\sum_t
\log\pi_\theta(f_t\mid I,q,f_{<t}).
\label{eq:fact-logprob}
\end{equation}
The prompt contains the image and the task instruction. The statement $f$ appears only as a target, so both images are evaluated with the same instruction and the same target prefix at each step. The score difference between the supporting image $I^+$ and the conflicting image $I^-$ is
\begin{equation}
\Delta_f
=
\ell_\theta(f\mid I^+,q)
-
\ell_\theta(f\mid I^-,q).
\label{eq:fact-difference}
\end{equation}
We penalize small differences with the smooth margin loss
\begin{equation}
\mathcal{L}_{\mathrm{pair}}
=
\operatorname{softplus}(m-\Delta_f),
\label{eq:pair-loss}
\end{equation}
where $m$ is the target margin. This penalty encourages a larger gap even when $\Delta_f=0$, and its gradient weakens as $\Delta_f$ grows.

The model can widen the gap simply by lowering the likelihood of the statement under the conflicting image. To retain a direct incentive to generate supported findings, we include positive fact supervision,
$\mathcal{L}_{\mathrm{fact}}=-\ell_\theta(f\mid I^+,q)$,
and supervision on the full report,
$\mathcal{L}_{\mathrm{report}}=-\ell_\theta(y^*\mid I,q)$,
in both configurations. The report objectives are
\begin{align}
\mathcal{L}_{A}
&=
\mathcal{L}_{\mathrm{GRPO}}
+\lambda_r\mathcal{L}_{\mathrm{report}}
+\lambda_f\mathcal{L}_{\mathrm{fact}},
\label{eq:loss-a}\\
\mathcal{L}_{B}
&=
\mathcal{L}_{A}
+\lambda_p\mathcal{L}_{\mathrm{pair}}.
\label{eq:loss-b}
\end{align}

The weights $\lambda_r$, $\lambda_f$, and $\lambda_p$ control the contributions of complete reports, positive statements, and paired comparisons, respectively. Configuration B adds only the pairing term to the objective of A. A larger margin alone cannot tell us which of the two likelihoods changed or whether the model will mention the finding during free generation. These questions require separate examination of the two scores, their difference, and the generated report.

To limit memory use, we replay the two forward passes sequentially with their respective gradient coefficients and check gradient consistency before and after replay. The sampler cycles through supporting examinations and rotates their conflicting counterparts across rounds. This schedule prevents an examination with many possible partners from dominating training. The pairing loss updates only the report model.

\subsection{Training Procedure and Invalid Rewards}
\label{sec:training}

Algorithm~\ref{alg:training} describes one training run. Each task uses its own policy and data. For report generation, the choice of A or B determines whether the update includes the pairing term.

\begin{algorithm*}[!t]
\caption{Training one task model in MMedVLM-GR}
\label{alg:training}
\small
\begin{algorithmic}[1]
\Require Task $\tau$, initial policy $\pi_0$, frozen reference policy $\pi_{\mathrm{ref}}$, schedule of $K$ attempts, group size $G$, and, for IU-Xray, configuration $a\in\{A,B\}$, fact pairs, and invalid group budget $H$.
\Ensure Trained language adapters and, for report generation, the updated visual merger.
\State Initialize $\pi_\theta\leftarrow\pi_0$ and invalid counter $h\leftarrow 0$.
\For{each scheduled $(I,q,y^*)$}
  \State Set $x=(I,q)$ and sample $y_{1:G}$ from the current rollout policy $\pi_{\mathrm{old}}(\cdot\mid x)$. Store each token's rollout log probability.
  \State Compute $r_i=R_\tau(y_i,y^*)$ for each candidate using Eq.~\eqref{eq:vqa-reward} for VQA or Eq.~\eqref{eq:rrg-reward} for RRG.
  \If{$\tau=\mathrm{RRG}$ and any $r_i$ is invalid}
    \State Record the group and set $h\leftarrow h+1$.
    \If{$h>H$}
      \State Terminate the current run.
    \Else
      \State Continue to the next attempt.
    \EndIf
  \EndIf
  \State Compute $\bar r=G^{-1}\sum_i r_i$ and the population standard deviation $s_r$. Set $\hat A_i=(r_i-\bar r)/(s_r+\epsilon)$, or zero for all candidates if reward dispersion is below the threshold.
  \State Compute $\rho_{i,t}=\exp(\log\pi_\theta-\log\pi_{\mathrm{old}})$ and $k_{i,t}$ for sampled tokens. Set $J\leftarrow\mathcal{L}_{\mathrm{GRPO}}$ using Eq.~\eqref{eq:grpo-loss}.
  \If{$\tau=\mathrm{RRG}$}
    \State Select the scheduled $(I^+,I^-,f)$ and set $J\leftarrow J+\lambda_r\mathcal{L}_{\mathrm{report}}+\lambda_f\mathcal{L}_{\mathrm{fact}}$.
    \If{$a=B$}
      \State Compute $\Delta_f=\ell_\theta(f\mid I^+,q)-\ell_\theta(f\mid I^-,q)$ and set $J\leftarrow J+\lambda_p\operatorname{softplus}(m-\Delta_f)$.
    \EndIf
  \EndIf
  \State Minimize $J$ using $\nabla_{\theta_{\mathrm{train}}}J$ with all other parameters frozen.
\EndFor
\State Save the language adapters and, for RRG, the visual merger.
\end{algorithmic}
\end{algorithm*}

If GREEN returns invalid feedback for any report, we skip the entire group, including its auxiliary losses. We neither substitute a lexical reward nor resample candidates. Each skipped group counts toward the fixed attempt budget, and the run stops if the number of invalid groups exceeds $H$. We record all attempts, completed updates, raw evaluator outputs, and checkpoint identifiers. Skipping invalid groups avoids treating a parsing failure as evidence of a poor report. It can also bias training if failures occur more often on difficult examples. Equal attempt budgets therefore need not imply equal numbers of updates or equal computational costs.

\section{Experiments and Analysis}

We evaluate whether the choice of reward affects open and closed answers differently and whether comparing a fixed finding across images improves freely generated reports. Table~\ref{tab:main-results} summarizes the results across datasets. Table~\ref{tab:training-objectives} compares training objectives under a common protocol for each task. We evaluate adaptation to CheXpert Plus separately.

\begin{table*}[t]
\centering
\caption{Results on four datasets. Open and Closed denote recall and match (\%). BLEU averages BLEU-1 through BLEU-4. R-L and MET denote ROUGE-L and METEOR. Baselines for SLAKE, VQA-RAD, and IU-Xray follow~\citet{mmedpo2025}. Bold marks the highest score on each of these datasets. On CheXpert Plus, our model uses additional Findings supervision.  (\ref{app:baselines}). Table~\ref{tab:training-objectives} compares training objectives under matched protocols.}
\label{tab:main-results}
\small
\setlength{\tabcolsep}{2pt}
\renewcommand{\arraystretch}{1.03}
\begin{tabular*}{\linewidth}{@{\extracolsep{\fill}}l*{10}{c}@{}}
\toprule
\multirow{2}{*}{Method} & \multicolumn{2}{c}{SLAKE} & \multicolumn{2}{c}{VQA-RAD} & \multicolumn{3}{c}{IU-Xray} & \multicolumn{3}{c}{CheXpert Plus}\\
\cmidrule(lr){2-3}\cmidrule(lr){4-5}\cmidrule(lr){6-8}\cmidrule(lr){9-11}
& Open & Closed & Open & Closed & BLEU & R-L & MET & BLEU & R-L & MET\\
\midrule
\multicolumn{11}{@{}l}{\textit{Base initialization}}\\
LLaVA-Med v1.5~\citep{llava_med2023} & 44.26 & 61.30 & 29.24 & 63.97 & 14.56 & 10.31 & 10.95 & 10.69 & 10.79 & 11.02\\
Self-Rewarding~\citep{self_rewarding2024} & 42.63 & 61.30 & 33.29 & 64.17 & 14.20 & 10.38 & 10.52 & 11.24 & 10.67 & 11.05\\
DPO~\citep{dpo2023} & 49.30 & 62.02 & 29.76 & 64.70 & 16.08 & 12.95 & 17.13 & 11.67 & 10.87 & 11.15\\
POVID~\citep{povid2024} & 52.43 & 70.35 & 31.77 & 65.07 & 20.80 & 24.33 & 30.05 & 11.69 & 11.11 & 11.21\\
SIMA~\citep{sima2024} & 51.77 & 69.10 & 31.23 & 64.80 & 17.11 & 22.87 & 29.10 & 11.64 & 11.02 & 10.71\\
FiSAO~\citep{fiao2024} & 52.69 & 70.46 & 32.70 & 64.11 & 21.06 & 25.72 & 30.82 & 11.81 & 11.14 & 10.89\\
STLLaVA-Med~\citep{stllava_med2024} & 48.65 & 61.75 & 30.17 & 64.38 & 16.11 & 10.58 & 10.51 & 11.59 & 10.69 & 11.04\\
MMedPO~\citep{mmedpo2025} & 53.99 & 73.08 & 36.36 & 66.54 & 23.49 & 29.52 & 34.16 & 13.40 & 12.81 & 14.34\\
\midrule
\multicolumn{11}{@{}l}{\textit{Supervised fine-tuning and subsequent preference optimization}}\\
SFT~\citep{mmedpo2025} & 50.45 & 65.62 & 31.38 & 64.26 & 22.75 & 28.86 & 33.66 & 12.92 & 11.75 & 12.51\\
SFT + Self-Rewarding~\citep{self_rewarding2024} & 50.62 & 65.89 & 32.69 & 65.89 & 22.89 & 28.97 & 33.93 & 12.67 & 11.56 & 12.54\\
SFT + DPO~\citep{dpo2023} & 53.50 & 69.47 & 32.88 & 64.33 & 23.07 & 29.97 & 34.89 & 12.90 & 11.94 & 13.01\\
SFT + POVID~\citep{povid2024} & 52.18 & 70.67 & 32.95 & 64.97 & 23.95 & 29.75 & 34.63 & 12.36 & 12.02 & 12.94\\
SFT + SIMA~\citep{sima2024} & 51.75 & 69.28 & 32.50 & 64.08 & 23.90 & 29.41 & 34.45 & 12.97 & 11.79 & 12.89\\
SFT + FiSAO~\citep{fiao2024} & 52.80 & 70.82 & 32.94 & 65.77 & 23.57 & 29.88 & 35.01 & 13.53 & 12.30 & 13.42\\
SFT + STLLaVA-Med~\citep{stllava_med2024} & 52.72 & 66.69 & 33.72 & 64.70 & 22.79 & 28.98 & 34.05 & 12.73 & 11.64 & 12.84\\
SFT + MMedPO~\citep{mmedpo2025} & 55.23 & 75.24 & 34.03 & 67.64 & 24.00 & 30.13 & 35.17 & 13.85 & 15.21 & 14.58\\
\midrule
\textbf{MMedVLM-GR (ours)} & \textbf{62.93} & \textbf{79.57} & \textbf{39.46} & \textbf{75.12} & \textbf{25.35} & \textbf{34.55} & \textbf{37.37} & \textbf{14.57} & \textbf{19.93} & \textbf{15.46}\\
\bottomrule
\end{tabular*}
\end{table*}

\begin{table*}[t]
\centering
\caption{Training objectives and local results on a scale from 0 to 100. In (a), SFT and GRPO start independently from LLaVA-Med v1.5. Adapted models report the mean and sample standard deviation over three seeds. In (b), A and B start from the same Qwen2-VL SFT checkpoint and use one seed. Y and N indicate active and inactive objectives during adaptation.}
\label{tab:training-objectives}
\footnotesize
\renewcommand{\arraystretch}{1.08}
\setlength{\tabcolsep}{1.5pt}
\begin{minipage}[t]{0.435\linewidth}
\centering
\textbf{(a) VQA-RAD, 451 questions}\par\smallskip
\begin{tabular*}{\linewidth}{@{\extracolsep{\fill}}lcccc@{}}
\toprule
Model & SFT & GRPO & Open recall & Closed match\\
\midrule
Base & N & N & 32.12 & 65.81\\
SFT & Y & N & $34.16\pm1.48$ & $75.25\pm1.70$\\
GRPO (ours) & N & Y & $39.46\pm0.65$ & $75.12\pm0.77$\\
\bottomrule
\end{tabular*}
\end{minipage}\hfill
\begin{minipage}[t]{0.54\linewidth}
\centering
\textbf{(b) IU-Xray, 590 single-view examinations}\par\smallskip
\begin{tabular*}{\linewidth}{@{\extracolsep{\fill}}l*{7}{c}@{}}
\toprule
Model & GRPO & $\mathcal{L}_{\rm report}$ & $\mathcal{L}_{\rm fact}$ & $\mathcal{L}_{\rm pair}$ & BLEU & ROUGE-L & METEOR\\
\midrule
SFT start & N & N & N & N & 20.64 & 33.73 & 31.37\\
A & Y & Y & Y & N & 21.12 & 34.04 & 31.76\\
B (ours) & Y & Y & Y & Y & 25.35 & 34.55 & 37.37\\
\bottomrule
\end{tabular*}
\end{minipage}
\end{table*}

\subsection{Experimental Setup}

\noindent\textbf{Datasets.} We evaluate Med-VQA on the English subset of SLAKE~\citep{slake2021} and on VQA-RAD~\citep{vqarad2018}, with 1,061 and 451 test questions, respectively. For RRG, we use the first image from each of 590 IU-Xray examinations~\citep{iu_xray2016}. We also evaluate the model on 483 CheXpert Plus examinations after supervised adaptation to the Findings section of reports from that dataset~\citep{chexpertplus2024}. \ref{app:data} details the splits and filtering rules.

\noindent\textbf{Implementation.} We train language LoRA adapters on LLaVA-Med v1.5 for three epochs with rank 128 and scaling factor 256. The learning rates are $5\times10^{-7}$ for GRPO and $5\times10^{-6}$ for SFT. VQA evaluation uses the sampling settings of each experiment. For RRG, we update the language adapters (rank 8) and visual merger of Qwen2-VL at a learning rate of $10^{-6}$. Both tasks use $G=4$ and $\beta=0.02$. For report training, we set $\eta=0.2$, $\lambda_r=\lambda_f=\lambda_p=0.1$, $m=0.05$, and the random seed to 42. We sample reports with temperature 1 and top-$p$ 1 during training and use greedy decoding at evaluation. Each configuration allows 128 attempts and stops if more than 6 groups yield invalid GREEN feedback. Configurations A and B complete 126 and 125 updates, respectively. \ref{app:impl} gives the full settings.

\noindent\textbf{Baselines.} We compare the base LLaVA-Med v1.5 model~\citep{llava_med2023} with SFT, DPO~\citep{dpo2023}, and MMedPO~\citep{mmedpo2025}. For IU-Xray, our primary baseline is the Qwen2-VL SFT checkpoint from which both report configurations start. This comparison holds the backbone and prior adaptation fixed.

Additional baselines include Self-Rewarding~\citep{self_rewarding2024}, STLLaVA-Med~\citep{stllava_med2024}, POVID~\citep{povid2024}, SIMA~\citep{sima2024}, and FiSAO~\citep{fiao2024}. These methods differ in how they obtain preferences, from model judgments to visual perturbations and encoder feedback. \ref{app:baselines} documents the sources of these scores and distinguishes published results from local evaluations.

\noindent\textbf{Metrics.} We report open answer recall and closed answer match for Med-VQA. For RRG, we report BLEU~\citep{bleu2002}, ROUGE-L~\citep{rouge2004}, and METEOR~\citep{meteor2005} on a scale from 0 to 100. Our BLEU score averages BLEU-1 through BLEU-4. We use GREEN only during training. The report metrics therefore measure agreement with reference text without reusing the training evaluator.

\subsection{Main Results}

\noindent\textbf{Medical visual question answering.} Table~\ref{tab:main-results} compares our scores with published results. On SLAKE, MMedVLM-GR achieves 62.93\% open answer recall and 79.57\% closed answer match. The corresponding published SFT scores are 50.45\% and 65.62\%, a difference of 12.48 and 13.95 percentage points. The gaps narrow to 8.94 and 6.49 points against MMedPO (53.99\% and 73.08\%) and to 7.70 and 4.33 points against SFT + MMedPO (55.23\% and 75.24\%).

On VQA-RAD, MMedVLM-GR scores 39.46\% and 75.12\%, exceeding the published SFT results (31.38\% and 64.26\%) by 8.08 and 10.86 percentage points. The differences are 3.10 and 8.58 points relative to MMedPO (36.36\% and 66.54\%) and 5.43 and 7.48 points relative to SFT + MMedPO (34.03\% and 67.64\%). These comparisons depend on the evaluation protocol. In particular, local SFT achieves a much higher closed answer score than the published SFT baseline. We therefore use Table~\ref{tab:training-objectives}(a) to compare the two training objectives directly.

\noindent\textbf{Report generation on IU-Xray.} Configuration B achieves 25.35 BLEU, 34.55 ROUGE-L, and 37.37 METEOR on 590 examinations (Table~\ref{tab:main-results}). Relative to the published MMedPO scores (23.49, 29.52, and 34.16), the differences are 1.86, 5.03, and 3.21 points, or 7.92\%, 17.04\%, and 9.40\%, respectively. Relative to SFT + MMedPO (24.00, 30.13, and 35.17), the differences are 1.35, 4.42, and 2.20 points, or 5.63\%, 14.67\%, and 6.26\%. Differences in backbones, training data, and decoding limit what these comparisons reveal about the training objective.

\noindent\textbf{Adaptation to CheXpert Plus.} Starting from the IU-Xray checkpoint of configuration B, we fine-tuned MMedVLM-GR for one epoch on the Findings sections of 1,948 CheXpert Plus training reports. On the 483 test examinations, the adapted model outperformed SFT + MMedPO, the strongest baseline on CheXpert Plus, across all three metrics (Table~\ref{tab:main-results}). The largest gain was 4.72 points in ROUGE-L (19.93 vs. 15.21). BLEU increased by 0.72 points (14.57 vs. 13.85) and METEOR by 0.88 points (15.46 vs. 14.58).

\subsection{Ablation Studies}

\noindent\textbf{Training objectives for VQA.} Table~\ref{tab:training-objectives}(a) compares three LLaVA-Med v1.5 policies on the same 451 VQA-RAD questions. We evaluate the base model once and report means and sample standard deviations over seeds 42, 43, and 44 for SFT and GRPO. Relative to the base model, SFT improves open answer recall and closed answer match by 2.04 and 9.44 percentage points, while GRPO improves them by 7.34 and 9.31 points, respectively, using the displayed scores. Compared directly with SFT, GRPO raises recall from 34.16\% to 39.46\%, a gain of 5.30 points, while closed answer match falls by 0.13 points from 75.25\% to 75.12\%. Thus, the gain concerns coverage of open answers.

\noindent\textbf{Training objectives for reports.} Table~\ref{tab:training-objectives}(b) compares the SFT checkpoint with configurations A and B under the same decoding protocol. A combines GRPO rewards from GREEN with supervision on complete reports and positive findings. Its scores of 21.12, 34.04, and 31.76 exceed the initial scores of 20.64, 33.73, and 31.37 on all three metrics. This comparison measures the combined effect of the three objectives. We did not evaluate an unadapted Qwen2-VL model or a variant trained with the GREEN reward alone.

\begin{figure}[t]
  \centering
  \includegraphics[width=\linewidth]{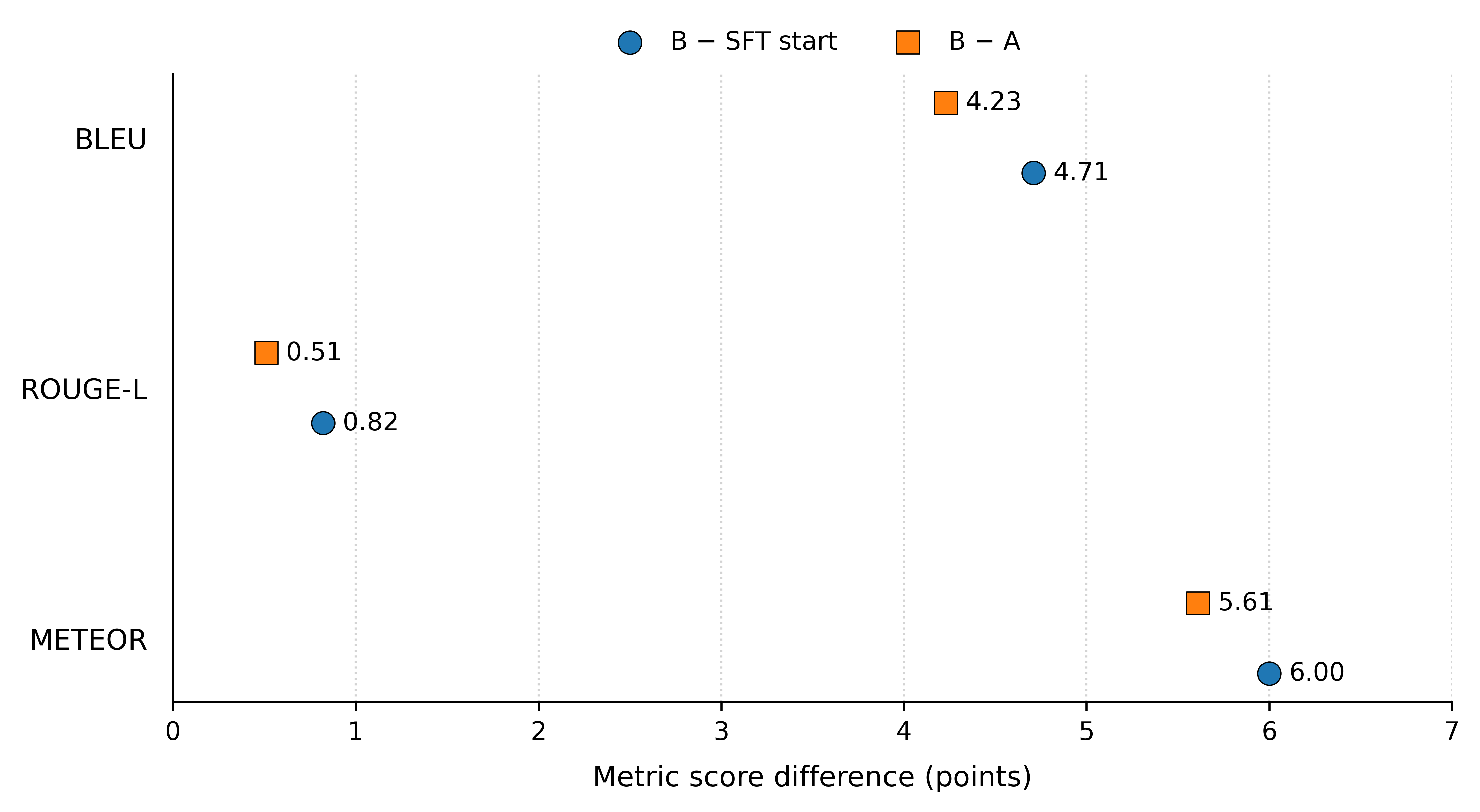}
  \caption{Differences in text scores on 590 single-view IU-Xray examinations. Blue circles compare B with its SFT initialization. Orange squares compare B with A, which omits the pairing loss. Each point represents a difference on a scale from 0 to 100 for one training seed.}
  \label{fig:iu-differences}
\end{figure}

\noindent\textbf{Effect of fact pairing.} Figure~\ref{fig:iu-differences} separates the change from the SFT checkpoint from the change associated with pairing. B improves BLEU, ROUGE-L, and METEOR over the starting checkpoint by 4.71, 0.82, and 6.00 points. Compared with A, B gains 4.23, 0.51, and 5.61 points, respectively. The largest difference occurs on METEOR and the smallest on ROUGE-L. Both runs use seed 42 and 128 attempts, but invalid GREEN outputs leave 126 updates for A and 125 for B. We report point estimates because the current aggregate results do not support examination-level confidence intervals.

\begin{table}[t]
\centering
\caption{Ablations on SLAKE. All variants use seed 42 except the default, which reports the mean and sample standard deviation over three seeds. Scores are percentages. Group size and update frequency change the computational budget.}
\label{tab:slake-ablation}
\footnotesize
\setlength{\tabcolsep}{3pt}
\begin{tabularx}{\linewidth}{@{}>{\raggedright\arraybackslash}Xcc@{}}
\toprule
Configuration & \makecell{Open\\recall} & \makecell{Closed\\match}\\
\midrule
Without KL & 60.49 & 76.68\\
Without division by $s_r$ & 56.42 & 79.57\\
$G=2$ & 57.22 & 79.33\\
$G=8$ & 65.56 & 80.29\\
Exact-match reward & 44.23 & 82.93\\
Attention-only LoRA & 56.00 & 77.40\\
Two updates per group & 65.37 & 81.01\\
Negation heuristic & 63.76 & 80.53\\
Default GRPO (three seeds) & $62.93\pm1.31$ & $79.57\pm0.87$\\
\bottomrule
\end{tabularx}
\end{table}

\begin{table}[t]
\centering
\caption{Ablations on VQA-RAD. All variants use seed 42 except the default, which reports the mean and sample standard deviation over three seeds. Scores are percentages. Group size and update frequency change the computational budget.}
\label{tab:vqarad-ablation}
\footnotesize
\setlength{\tabcolsep}{3pt}
\begin{tabularx}{\linewidth}{@{}>{\raggedright\arraybackslash}Xcc@{}}
\toprule
Configuration & \makecell{Open\\recall} & \makecell{Closed\\match}\\
\midrule
Without KL & 40.28 & 76.84\\
Without division by $s_r$ & 36.74 & 75.00\\
$G=2$ & 35.50 & 71.69\\
$G=8$ & 41.54 & 74.63\\
Exact-match reward & 32.36 & 76.47\\
Attention-only LoRA & 35.65 & 73.90\\
Two updates per group & 41.42 & 75.00\\
Negation heuristic & 40.48 & 73.90\\
Default GRPO (three seeds) & $39.46\pm0.65$ & $75.12\pm0.77$\\
\bottomrule
\end{tabularx}
\end{table}

\noindent\textbf{Group size and repeated updates.} Tables~\ref{tab:slake-ablation} and~\ref{tab:vqarad-ablation} show how sampling and update frequency affect VQA. Increasing $G$ from 2 to 8 raises open answer recall from 57.22\% to 65.56\% on SLAKE and from 35.50\% to 41.54\% on VQA-RAD. Closed answer match increases by 0.96 and 2.94 percentage points, respectively. Updating twice on the same candidates yields similar recall (65.37\% and 41.42\%). Larger groups require more generations, whereas repeated updates reuse the sampled responses. These runs use different computational budgets, so the scores alone cannot establish which strategy is more efficient.

\noindent\textbf{Answer rewards and regularization.} On SLAKE, exact matching gives the highest closed answer score (82.93\%) and the lowest open answer recall (44.23\%) among the configurations in Table~\ref{tab:slake-ablation}. A binary reward assigns the same score to a partially correct answer and one with no overlap, whereas token F1 distinguishes them. Removing the division by the reward standard deviation yields recall of 56.42\% on SLAKE and 36.74\% on VQA-RAD. Removing the KL penalty yields 60.49\% and 40.28\%, respectively. Restricting LoRA to attention modules gives 56.00\% and 35.65\%, while the negation heuristic gives 63.76\% and 40.48\%. Each ablation uses seed 42. The default row averages three seeds, so differences from that row also reflect variation across runs.

\subsection{Further Analysis}

\noindent\textbf{Development and evaluation conditions.} We also compare the two report objectives on 64 development examinations using both views (\ref{app:development}). The three scores increase with pairing, but the differences are smaller than those on the 590 examinations in Table~\ref{tab:training-objectives}(b). The development subset was inspected repeatedly, and the two evaluations differ in both the examinations and the number of views. We cannot attribute the difference in scores to the second view.

\noindent\textbf{Report repetition and truncation.} On IU-Xray, the most frequent report accounts for 9.49\% of generations from the SFT checkpoint, 22.03\% from A, and 15.25\% from B. The corresponding numbers of truncated reports are 4, 16, and 22. Adding the pairing loss reduces repetition relative to A but increases truncation. Both variants repeat their most frequent report more often than the SFT checkpoint. The gains in text overlap therefore coexist with less consistent completion of reports.

\begin{figure}[t]
  \centering
  \includegraphics[width=\linewidth]{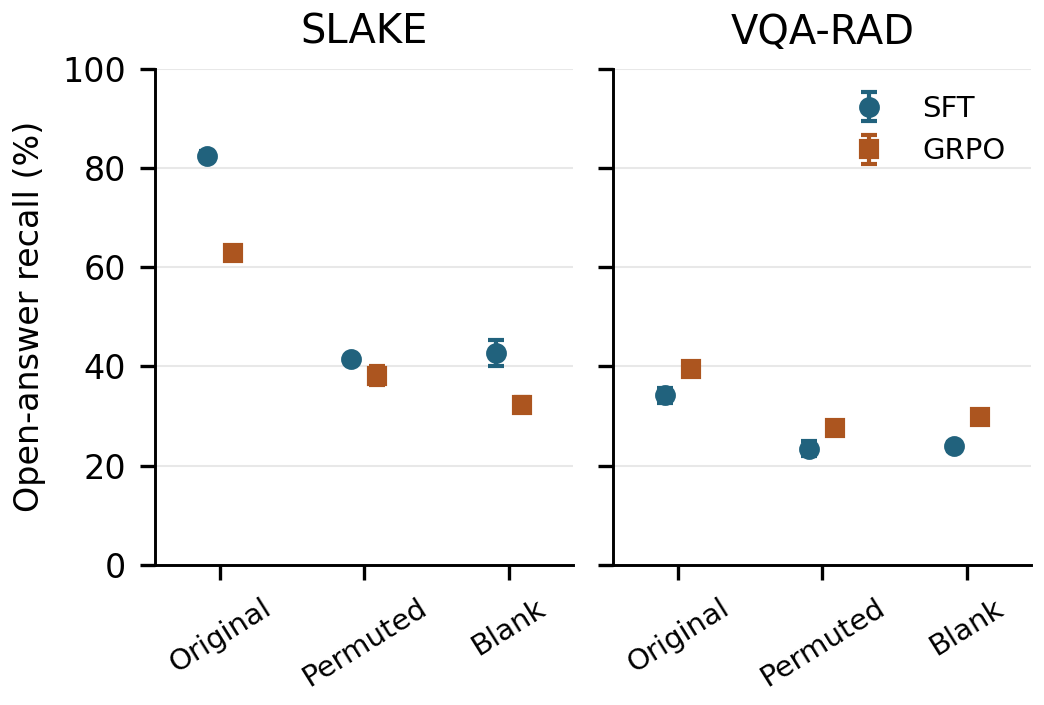}
  \caption{Open answer recall on SLAKE and VQA-RAD with the original images, permuted images, or blank inputs. Points show the mean over three training seeds. Error bars show one sample standard deviation.}
  \label{fig:visual-intervention}
\end{figure}

\noindent\textbf{Sensitivity to visual input.} We retain the questions and replace each image with a permuted or blank input (Fig.~\ref{fig:visual-intervention}). Permutation reduces GRPO recall from 62.93\% to 38.12\% on SLAKE and from 39.46\% to 27.55\% on VQA-RAD. Local SFT starts above GRPO on SLAKE and shows a larger drop after permutation. On VQA-RAD, GRPO starts above SFT and retains a higher recall under both interventions. These results show that changing visual input affects both models. Neither intervention isolates a specific finding, so the magnitude of the drop cannot establish whether a model identified the correct image region or reached a clinically valid conclusion.

\begin{figure*}[t]
  \centering
  \includegraphics[width=\linewidth,height=0.80\textheight,keepaspectratio]{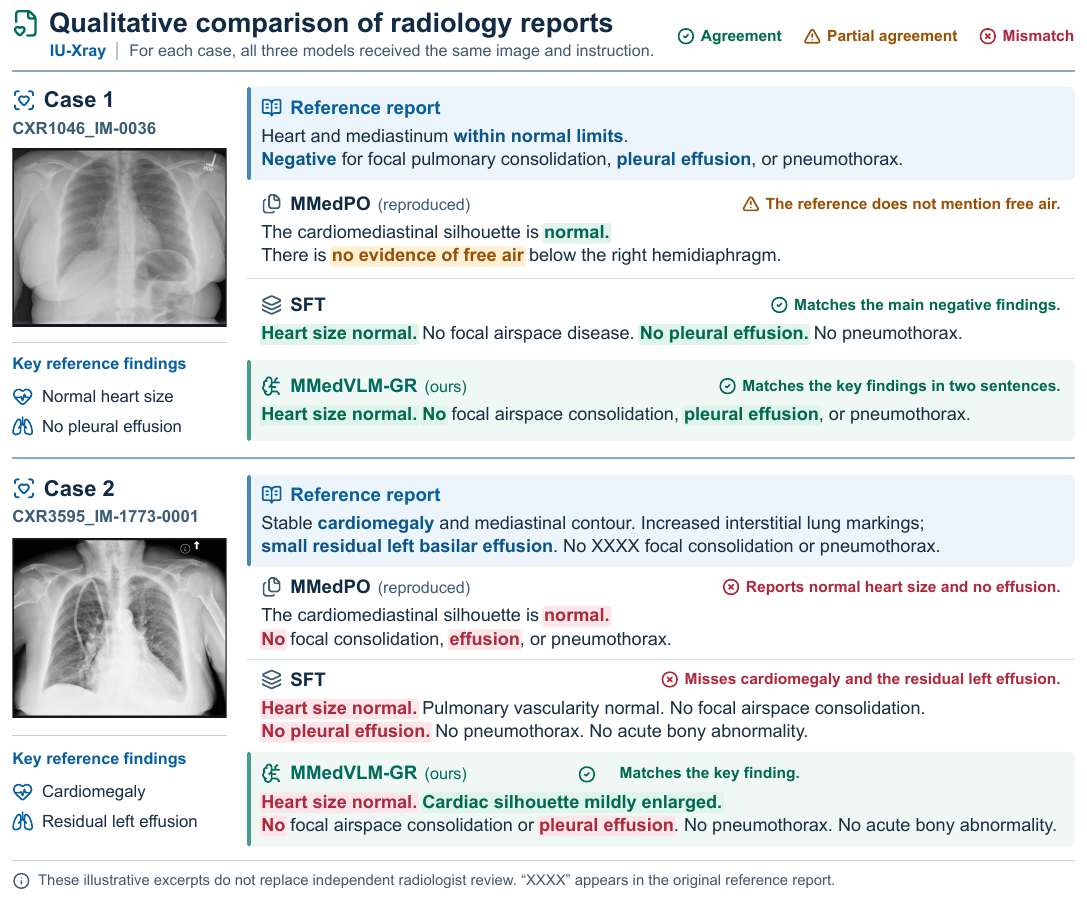}
  \caption{Selected report excerpts for two IU-Xray examinations. Each radiograph appears beside its reference findings and the outputs of MMedPO, SFT, and MMedVLM-GR. Green indicates agreement with the reference, red marks missing or conflicting findings, and orange highlights partial agreement or an additional statement. The annotations compare text without independent radiologist review.}
  \label{fig:case-analysis}
\end{figure*}

\noindent\textbf{Case analysis.} Figure~\ref{fig:case-analysis} compares reports generated from the same image and instruction by the local MMedPO checkpoint, SFT, and MMedVLM-GR. For CXR1046\_IM-0036, the reference describes a normal heart and mediastinum and no focal consolidation, pleural effusion, or pneumothorax. Both SFT and MMedVLM-GR reproduce the principal negative findings. MMedPO adds a statement about subdiaphragmatic free air that the reference does not address.

For CXR3595\_IM-1773-0001, the reference describes cardiomegaly and a small residual left pleural effusion. MMedPO and SFT describe the heart as normal and miss the effusion. MMedVLM-GR mentions a mildly enlarged cardiac silhouette but also states that heart size is normal and denies pleural effusion. The same report can therefore contain a correct phrase, a contradictory statement, and an omitted abnormality. This example illustrates why higher text overlap can coexist with clinically important errors.

\subsection{Discussion and Limitations}

\noindent\textbf{What the metrics capture.} Open answer recall measures coverage of reference tokens. An answer can include those tokens and still give an incorrect or contradictory interpretation. Applying a stricter token overlap criterion to the same VQA-RAD predictions changes the ordering of SFT and GRPO. The comparison therefore depends on how the evaluator treats additional or partially matching text.

\noindent\textbf{What pairing establishes.} The comparison of A and B holds the initialization, GREEN evaluator, positive supervision, and attempt budget fixed. It provides our closest estimate of the effect of pairing, although the number of completed updates differs by one and the experiment uses a single seed. The higher METEOR score may reflect better selection of findings, closer reproduction of common phrases, or both. Even when the model assigns a higher probability to a statement under teacher forcing, it may omit or contradict that statement during free generation.

\noindent\textbf{Supervision and data independence.} The 40 training pairs cover only cardiomegaly and pleural effusion. They reuse some examinations and rely on report text without independent verification against the images. If GREEN fails more often on difficult cases, skipping invalid groups can also bias the updates. IU-Xray records lack usable patient identifiers, so checks based on image hashes cannot guarantee patient independence. We inspected the 64 development cases repeatedly and also examined the 590 evaluation cases during the study. The latter therefore provide limited evidence of performance on an untouched cohort.

\noindent\textbf{Transfer across institutions.} On CheXpert Plus, the additional 1,948 training records expose B to both the target population and the institution's wording. We also evaluated the test subset before adaptation. The resulting scores describe performance after supervised adaptation and cannot isolate the effects of GRPO, pairing, or changes in reporting style.

Determining whether the model reduces omissions, laterality errors, and unsupported statements requires evaluation of individual findings on independent data with radiologist review. The present experiments do not establish suitability for clinical deployment or treatment decisions.

\section{Conclusion}

MMedVLM-GR trains separate models for medical visual question answering and radiology report generation using group relative policy optimization. The VQA model scores answers according to their type. The report model combines feedback from GREEN with a comparison of the same statement across examinations whose reports explicitly disagree. On VQA-RAD, GRPO improves open answer recall by 5.30 percentage points over SFT with a common backbone, while closed answer match changes little. On SLAKE, the advantage over published baselines does not carry over to the local SFT comparison for open answers. On IU-Xray, adding the pairing loss increases BLEU, ROUGE-L, and METEOR by 4.23, 0.51, and 5.61 points in a single run, but more reports end prematurely. These results show closer agreement with reference text on the measured metrics. Determining whether the model also omits fewer findings or makes fewer errors in laterality requires independent cohorts, evaluation of individual findings, and radiologist review of the supporting image regions.

\appendix
\setcounter{table}{0}
\section{Datasets and Data Splits}
\label{app:data}
\renewcommand{\thetable}{\Alph{section}.\arabic{table}}
\renewcommand{\theHtable}{appendix.\Alph{section}.\arabic{table}}

\subsection{Dataset Overview}

\noindent\textbf{Medical visual question answering.} We use the English subset of the bilingual SLAKE dataset and the public question split of VQA-RAD~\citep{slake2021,vqarad2018}. SLAKE includes semantic annotations, and VQA-RAD contains questions and answers written by clinicians. Both datasets contain open and closed questions. Each observation in Table~\ref{tab:dataset-vqa} is a question and answer pair, so several observations may refer to one image.

\noindent\textbf{Radiology report generation.} IU-Xray pairs chest radiographs with reports. We use the established split of 2,069 training, 296 development, and 590 test examinations~\citep{iu_xray2016,memory_transformer2020}. Our main evaluation uses the first image from each test examination. We use 64 development examinations with two views for exploratory analysis.

For CheXpert Plus~\citep{chexpertplus2024}, we select one frontal radiograph per patient and use the Findings section of the corresponding report as the reference. We split the data by patient identifier.

\subsection{Medical Visual Question Answering Splits}

\begin{table*}[t]
\centering
\caption{Question counts and test answer types. The 189 internal VQA-RAD development pairs come from the 1,797 public training pairs. SLAKE counts follow the public English split before filtering.}
\label{tab:dataset-vqa}
\small
\begin{tabular*}{\linewidth}{@{\extracolsep{\fill}}lcccc@{}}
\toprule
Dataset & Training pool & Validation & Test & Open / Closed test questions\\
\midrule
SLAKE (English) & 4,919 & 1,053 & 1,061 & 645 / 416\\
VQA-RAD & 1,797 & 189 (internal) & 451 & 179 / 272\\
\bottomrule
\end{tabular*}
\end{table*}

\noindent\textbf{SLAKE.} The public English test set contains 645 open and 416 closed questions. Removing one empty answer from the 4,919 training records leaves 4,918 pairs. Grouping these by image identifier yields 4,410 internal training pairs and 508 development pairs. The public validation set contains a separate 1,053 pairs.

\noindent\textbf{VQA-RAD.} The test set contains 179 open and 272 closed questions. The public split provides 1,797 training pairs and no separate validation set. Grouping the training pool by image identifier yields 1,608 internal training pairs and 189 development pairs. The official split separates questions and does not guarantee independence at the image or patient level.

\noindent\textbf{Training manifests.} The \texttt{train\_full} manifests contain all 4,918 SLAKE pairs and 1,797 VQA-RAD pairs in the respective training pools, including the internal development subsets. These subsets therefore overlap with the full training manifests.

\subsection{Radiology Report Generation Splits}

\begin{table*}[t]
\centering
\caption{Examination counts for report generation after text filtering. CheXpert Plus includes one frontal radiograph per patient.}
\label{tab:dataset-report}
\small
\begin{tabularx}{\linewidth}{@{}lrrr>{\raggedright\arraybackslash}X@{}}
\toprule
Dataset & Train & Development & Test & Unit and protocol\\
\midrule
IU-Xray & 2,069 & 296 & 590 & We split by examination and use the first image at test time.\\
CheXpert Plus & 1,948 & 245 & 483 & We split by patient and generate the Findings section.\\
\bottomrule
\end{tabularx}
\end{table*}

Table~\ref{tab:dataset-report} summarizes the report datasets. IU-Xray uses examinations as the unit of allocation, with 2,069 for training, 296 for development, and 590 for testing. For local evaluation, every model receives the same first image per examination and generates at most 192 new tokens by greedy decoding. We repeatedly inspected the 64 development examinations with two views during experimentation.

Before filtering, our CheXpert Plus split contains 2,000 training records, 250 development records, and 500 test patients. We remove placeholder text consisting solely of punctuation or standalone conjunctions, leaving 1,948 training and 245 development records. We exclude 17 test references containing only a slash and score the remaining 483 examinations. We evaluated this test subset before adaptation, so it cannot serve as an untouched external cohort.

\subsection{Construction of Fact Pairs}

\begin{table}[t]
\centering
\caption{Pairs extracted from IU-Xray training reports. Each pair links an explicit finding to a report that contradicts it.}
\label{tab:fact-pair-statistics}
\footnotesize
\setlength{\tabcolsep}{3pt}
\begin{tabularx}{\linewidth}{@{}l c >{\raggedright\arraybackslash}X@{}}
\toprule
Finding & Pairs & Pairing criterion\\
\midrule
Cardiomegaly & 26 & Opposing statements about heart size.\\
Pleural effusion & 14 & Explicit presence and absence of effusion.\\
Total & 40 & The 40 pairs include 21 distinct positive examinations.\\
\bottomrule
\end{tabularx}
\end{table}

Table~\ref{tab:fact-pair-statistics} summarizes the 40 pairs mined exclusively from IU-Xray training reports. Of these, 26 concern cardiomegaly and 14 concern pleural effusion. The pairs involve 21 distinct positive examinations because an examination can have several partners. Both reports must state the status of the finding explicitly. We exclude uncertain or missing descriptions. The labels come from the reports without independent verification by radiologists.

\section{Implementation Details and Hyperparameters}
\label{app:impl}

\subsection{Medical Visual Question Answering Branch}

For LLaVA-Med v1.5, we freeze the vision encoder, multimodal projector, and base language model. Only the language LoRA modules are trainable, with rank 128 and scaling factor 256. The training configuration specifies three epochs, learning rates of $5\times10^{-6}$ for SFT and $5\times10^{-7}$ for GRPO, group size $G=4$, and KL coefficient $\beta=0.02$. For SFT and default GRPO, we report means and sample standard deviations across seeds 42, 43, and 44. Local runs of Base, DPO, and MMedPO use one seed each. All component ablations use seed 42.

\subsection{Radiology Report Generation Branch}

We initialize both configurations from the same Qwen2-VL SFT checkpoint. We train the language LoRA modules (rank 8) and the visual merger, keeping the vision backbone and base language model frozen. We use a GRPO learning rate of $1\times10^{-6}$, group size $G=4$, KL coefficient $\beta=0.02$, and clipping parameter $\eta=0.2$. The loss weights are $\lambda_r=0.1$ for full reports, $\lambda_f=0.1$ for positive findings, and $\lambda_p=0.1$ for pairing when enabled. We set $m=0.05$ and use seed 42. Rollouts use temperature 1 and top-$p$ 1.

We schedule 128 attempts for each configuration. Invalid GREEN feedback for any candidate causes us to skip the entire group without rescoring or resampling. We terminate a run if the number of invalid groups exceeds 6. A completes 126 updates and B completes 125. Valid groups with identical rewards have zero advantages.

\subsection{Supervised Adaptation to CheXpert Plus}

Starting from configuration B trained on IU-Xray, we fine-tune the language LoRA modules and visual merger for one epoch on the Findings sections of 1,948 CheXpert Plus reports. Both use a learning rate of $1\times10^{-5}$. We evaluate by greedy decoding on 483 test examinations, each with one frontal radiograph from a distinct patient.

\subsection{Evaluation Protocol for Report Generation}

On IU-Xray, we evaluate each training configuration on the same 590 single-view examinations using BLEU, ROUGE-L, and METEOR. We report the absolute scores for each configuration and the corresponding pairwise differences. In particular, we compare configurations A and B to assess the contribution of the proposed image-conditioned fact-pairing loss.
On CheXpert Plus, we adopt a patient-level data split and evaluate the models on 483 test examinations with valid reference reports. We compare the performance of the adapted model with that of the baselines using the same three evaluation metrics. For both datasets, we use fixed model checkpoints and greedy decoding to ensure consistent evaluation conditions.

\section{Comparison Baselines}
\label{app:baselines}
\setcounter{table}{0}

\subsection{Basic Training Baselines}

Base denotes a model without task adaptation in this study. SFT maximizes the likelihood of reference text under teacher forcing. The VQA baseline uses LLaVA-Med v1.5. For RRG, we evaluate the Qwen2-VL SFT checkpoint before the additional updates that produce configurations A and B.

\subsection{Preference Optimization and Medical Alignment Baselines}

\begin{table*}[t]
\centering
\caption{Preference optimization baselines. The source column refers to SLAKE, VQA-RAD, and IU-Xray in Table~\ref{tab:main-results}.}
\label{tab:baseline-mechanisms}
\small
\begin{tabularx}{\linewidth}{@{}>{\raggedright\arraybackslash}p{0.18\linewidth} >{\raggedright\arraybackslash}X >{\raggedright\arraybackslash}p{0.34\linewidth}@{}}
\toprule
Method & Preference signal & Source of comparison scores\\
\midrule
DPO \citep{dpo2023} & Learns from the relative likelihoods of preferred and dispreferred responses under a policy and a reference model. & Published comparison.\\
Self-Rewarding \citep{self_rewarding2024} & Iteratively refines preferences using judgments from the model itself. & Published MMedPO results.\\
STLLaVA-Med \citep{stllava_med2024} & Uses GPT-4o to select preference pairs during medical self-training. & Published MMedPO results.\\
POVID \citep{povid2024} & Creates dispreferred examples through plausible hallucinations and perturbations of the input image. & Published MMedPO results.\\
FiSAO \citep{fiao2024} & Uses feedback from the model's visual encoder. & Published MMedPO results.\\
SIMA \citep{sima2024} & Selects pairs from generated responses through visual self-critique. & Published MMedPO results.\\
MMedPO \citep{mmedpo2025} & Weights preferences by the clinical relevance of the errors. & Published scores. We use the authors' checkpoint separately in the IU-Xray case analysis.\\
\bottomrule
\end{tabularx}
\end{table*}

Table~\ref{tab:baseline-mechanisms} groups the methods by their sources of supervision. DPO learns from paired responses~\citep{dpo2023}. Self-Rewarding uses the model as a judge~\citep{self_rewarding2024}, while STLLaVA-Med uses GPT-4o to select preferences during medical self-training~\citep{stllava_med2024}. POVID constructs plausible hallucinations and perturbs images~\citep{povid2024}. FiSAO uses feedback from the visual encoder~\citep{fiao2024}, and SIMA uses visual self-critique to select pairs~\citep{sima2024}. MMedPO introduces medical errors and perturbs lesion regions, then weights preferences by clinical relevance~\citep{mmedpo2025}.

\subsection{Result Provenance and Comparability}

We trained and evaluated MMedVLM-GR on SLAKE and VQA-RAD for medical visual question answering and on IU-Xray for radiology report generation. For these three datasets, we cross-checked the baseline scores in Table~\ref{tab:main-results} against the corresponding results reported by \citet{mmedpo2025}. Because the methods in Table~\ref{tab:main-results} differ in backbone and training history, we also conducted controlled experiments on VQA-RAD and IU-Xray. Table~\ref{tab:training-objectives} compares training objectives while holding the backbone fixed within each task.

For CheXpert Plus, we split the data by patient and evaluated report generation on 483 test examinations with scorable reference reports. We report BLEU, ROUGE-L, and METEOR, computing BLEU as the mean of BLEU-1 through BLEU-4. CXPMRG-Bench uses a different data split and reports BLEU-4~\citep{cxpmrgbench2025}, so we exclude its scores from direct comparison.
```


\section{Prompts and Model Inputs}

The policy receives an image and a question or instruction. GREEN receives the reference and candidate reports only after generation. The role labels and image placeholders below illustrate the inputs. Each backbone retains its own conversation format.

\noindent\textbf{D1. Medical VQA user input.} For SLAKE and VQA-RAD, the LLaVA-Med input constructor removes any existing image tokens from the question, prepends an image placeholder and a newline, and opens an empty assistant turn. The user input excludes the reference answer and reward.
\nopagebreak
\begin{quote}\small\ttfamily\raggedright
\textless image\textgreater\\
\{dataset question\}
\end{quote}

\noindent\textbf{D2. IU-Xray adaptation instruction (verbatim).} Only the adaptation instruction specifies how to handle blank or uninterpretable images. The fact pairing loss scores $f$ as a target under teacher forcing. It never appends the target to the user prompt.
\nopagebreak
\begin{quote}\small\ttfamily\raggedright
Describe the supplied chest radiograph image or images in 2-4 concise English sentences. Include only findings supported by the images. Do not include patient information, headings, recommendations, or follow-up advice. If the images are blank or uninterpretable, say they cannot be assessed; do not assume normal findings.
\end{quote}

\noindent\textbf{D3. IU-Xray evaluation instruction (verbatim).} The local MMedPO checkpoint in Fig.~\ref{fig:case-analysis} and the three Qwen policies use this instruction with their respective image and conversation formats. Evaluation omits the sentence limit used during adaptation.
\nopagebreak
\begin{quote}\small\ttfamily\raggedright
Please generate a chest X-ray report based only on the supplied image or images. Include the findings and impression, without headings, recommendations, or explanatory commentary.
\end{quote}

\noindent\textbf{D4. Frozen GREEN evaluator (abridged).} GREEN identifies additions, omissions, errors in location or severity, and fabricated or missing comparisons~\citep{green2024}. The reward uses only the parsed counts of matched findings and clinically significant errors. At test time, the policy has no access to GREEN, reference reports, or prompts for constructing dispreferred responses.
\nopagebreak
\begin{quote}\small\ttfamily\raggedright
Inputs: reference report, then candidate report.\\
Output sections: [Explanation], [Clinically Significant Errors], [Clinically Insignificant Errors], [Matched Findings].
\end{quote}

\setcounter{table}{0}
\section{Exploratory Analysis of 64 Development Examinations}
\label{app:development}

\subsection{Purpose and Evaluation Conditions}

We evaluate A and B with two views for each of 64 IU-Xray development examinations. The main comparison in Table~\ref{tab:training-objectives}(b) uses one view for each of 590 different examinations. Both the case mix and the visual inputs change between evaluations.

We inspected this small subset repeatedly during development. Table~\ref{tab:dual-view-development} documents how the objectives behaved under these conditions. Our main estimates come from Tables~\ref{tab:main-results} and~\ref{tab:training-objectives}(b).

\begin{table}[t]
\centering
\caption{Exploratory results on 64 IU-Xray development examinations with two views each. The main evaluation in Table~\ref{tab:training-objectives} uses one view for each of 590 different examinations.}
\label{tab:dual-view-development}
\footnotesize
\setlength{\tabcolsep}{3pt}
\begin{tabularx}{\linewidth}{@{}>{\raggedright\arraybackslash}Xccc@{}}
\toprule
Strategy & BLEU & ROUGE-L & METEOR\\
\midrule
SFT starting point & 17.54 & 33.93 & 29.17\\
A (GREEN and supervised losses) & 16.62 & 33.98 & 29.01\\
B (A with fact pairing) & 17.30 & 34.26 & 29.50\\
\bottomrule
\end{tabularx}
\end{table}

On these 64 examinations, B exceeds A by 0.68 BLEU, 0.28 ROUGE-L, and 0.49 METEOR points. Relative to the SFT checkpoint, B scores 0.24 points lower on BLEU and 0.33 points higher on both ROUGE-L and METEOR. These exploratory differences are smaller than the respective gains of 4.23, 0.51, and 5.61 points over A in the main evaluation of 590 examinations. The two evaluations cannot isolate the contribution of an additional view.

\FloatBarrier
\bibliographystyle{model5-names}
\bibliography{references}

\end{document}